\documentclass[a4paper,fleqn]{cas-dc}

\usepackage[authoryear,longnamesfirst]{natbib}
\usepackage{amsmath,amssymb}
\usepackage{graphicx}
\usepackage{booktabs}
\usepackage{tikz}
\usepackage{placeins}
\usepackage{graphicx}
\usepackage{capt-of}
\usepackage{algorithm}
\usepackage{algpseudocode}
\usepackage{multirow}
\usepackage{tabularx}
\usepackage{makecell}

\usetikzlibrary{arrows.meta, positioning, calc}
\def\tsc#1{\csdef{#1}{\textsc{\lowercase{#1}}\xspace}}
\tsc{WGM}
\tsc{QE}

\begin{document}
\let\WriteBookmarks\relax
\def\floatpagepagefraction{1}
\def\textpagefraction{.001}

\shorttitle{AIS-assisted Lloyd's-mirror delay extraction}    

\shortauthors{A. A. Rozenkrantz and O. Gal}

\title[mode=title]{Single-Hydrophone Multi-Vessel TDOA Estimation Using AIS-Derived Information under Lloyd's-Mirror Interference}



%

\author[1]{Amit Arie Rozenkrantz}
\cormark[1]
\ead{amitroze02@gmail.com}
\credit{Conceptualization, Methodology, Software, Validation, Formal analysis, Investigation, Data curation, Visualization, Writing – original draft}

\author[1]{Oren Gal}
\ead{oren.gal@univ.haifa.ac.il}
\credit{Supervision, Writing – review \& editing}

\affiliation[1]{
    organization={Hatter Department of Marine Technologies, Leon H. Charney School of Marine Sciences, University of Haifa},
    addressline={199 Aba Khoushy Avenue},
    city={Haifa},
    postcode={3498838},
    country={Israel}
}

\cortext[cor1]{Corresponding author}















\begin{abstract}
Single-hydrophone extraction of time-difference-of-arrival (TDOA) trajectory is feasible for an isolated vessel under prominent Lloyd's-mirror interference, but becomes ambiguous in multi-vessel scenes due to the simultaneous superposition of acoustic contributions. This study considers a partially observed two-vessel scenario in which one vessel reports Automatic Identification System (AIS) information while the other remains non-reporting. Cepstral analysis is used to transform the periodic spectral structure induced by coherent direct and surface-reflected (D-SR) interference into localized structure in the quefrency domain. The AIS of the reporting vessel is used to construct a Gaussian heat-map prior representing its expected D-SR TDOA trajectory. This prior is combined with the mixture cepstrogram as a two-channel input to an encoder-decoder network, where extraction of the non-reporting vessel trajectory is formulated as an image-segmentation problem. A controlled simulation framework is developed using modeled vessel source spectra, analytical and BELLHOP-based time-varying propagation channels, and wind-generated ambient noise. Across the considered simulated scenarios, at 20 dB SNR, configuration-specific models achieve a normalized mean absolute TDOA error (NMAE) of $8 - 11\%$ in deep water and $6 - 12\%$  in near-range shallow water.
The results indicate a practical route toward single-hydrophone multi-vessel TDOA estimation using AIS-derived information in partially observed maritime scenes characterized by prominent Lloyd's-mirror interference.
\end{abstract}




\maketitle

\section{Introduction}

Localization of surface vessels is fundamental to maritime situational awareness. Large vessels are routinely monitored through maritime systems, e.g. Automatic Identification System (AIS), enabling the precise tracking by broadcasting dynamic operational (e.g. speed, course) and static identity (e.g. length, draught) information \cite{yang2019big, tetreault2005use}.However, AIS provides only a partial view of the maritime scene. The International Convention for the Safety of Life at Sea (SOLAS) specifies the classes of vessels subject to mandatory AIS carriage requirements~\cite{imoAISguidelines}, consequently, many vessels, e.g. fishing boats and warships are exempt from full compliance. In addition, deliberate AIS manipulation, including identity spoofing, false position reporting, and intentional transmission disabling, can further compromise the reliability of AIS-based tracking \cite{androjna2021ais}.

Passive acoustic monitoring (PAM) offers a non-intrusive means of maritime situational awareness in detection, classification, and localization. Ship underwater radiated noise (URN) consists of a line spectrum and a broadband continuous spectrum \cite{arveson2000radiated}. The line spectrum is primarily generated by vibrating machinery, e.g., engines, whose mechanical vibrations are transmitted through the ship structure and radiated into the surrounding water, particularly at low frequencies \cite{ross2013mechanics,arveson2000radiated}. Ship propulsion is driven by engine-generated torque transmitted through the propeller shaft, causing the propeller blades to rotate. The pressure difference across the propeller blade surfaces generates thrust that propels the vessel. When the local pressure falls below the vapor pressure of water, vapor cavities may form and subsequently collapse, giving rise to propeller cavitation~\cite{plesset1977bubble}. Cavitation-induced noise constitutes a major broadband component of ship URN and is strongly dependent on operating conditions, particularly vessel speed and propeller loading.

As URN from a transiting vessel propagates through the ocean waveguide, the received acoustic field acquires spatially dependent structure that contains information on source position, including range and depth, governed by the source-receiver geometry and the propagation environment. Matched-Field-Processing (MFP), \cite{baggeroer1993overview}, correlates the measured acoustic field with environment-specific replica fields generated over grid range-depth, in order to provide estimation of source, but requires detailed prior knowledge environment, e.g. sound-speed-profile (SSP), limiting its applicability in unknown or variable environments. Waveguide-invariant (WI) methods exploit range-frequency striation patterns arising from coherent interference among propagating modes \cite{chuprov1982interference, jensen2011computational}. For a moving source observed with a single sensor, WI-based localization requires knowledge of the source-receiver range rate to transform the measured time-frequency intensity representation, I(t,f), into the corresponding range-frequency representation, I(r,f), this information may not be available without prior knowledge or additional estimation \cite{rakotonarivo2012model}. Multi-path effect, caused by reflections and refractions in the acoustic waveguide introduce time-difference-of-arrival (TDOA) that can be exploited for range and depth estimation \cite{duan2014moving,ferguson2018sound}, but measurement uncertainty, e.g. which path's pair produced measured TDOA is substantial problem, solved by incorporating probabilistic data association between extracted and modeled TDOAs \cite{watkins2025sequential}

The Lloyd's mirror effect (LME) is a multipath-interference phenomenon in which the received acoustic field from a transiting vessel is dominated by 2 prominent paths, normally the direct (D) and surface-reflected (SR). The sea surface, when approximately flat, behaves as a specular reflector and can be approximated as a pressure-release boundary, introducing a phase reversal to the reflected pressure field. Consequently, the coherent superposition of the D-SR arrivals results in constructive and destructive interference, encoding information related to the source-receiver geometry \cite{jensen2011computational, qi2020passive}. LME is not restricted to a particular waveguide and has been analyzed and observed in different deep and shallow-water environments. Deep-ocean propagation can occur through distinct acoustic ducts and propagation zones, including the surface duct, deep sound channel, direct-arrival zone (DAZ), convergence zones, and reliable acoustic path (RAP) \cite{duan2012reliable,worcester2013north,liu2023investigating, gassmann2017deep}. In the RAP configuration, a receiver located below the critical depth can receive a strong direct arrival from a near-surface source without the medium-range shadow zone associated with other ducted propagation in that environment. In the DAZ, non-direct arrivals involving bottom interactions may undergo considerable attenuation, particularly when associated with large bottom grazing angles, allowing the direct and surface-reflected arrivals to dominate \cite{qiu2018reliable,qi2020passive}. In shallow water, repeated interactions with the sea surface and seabed generally produce a richer multipath field, and the ideal two-path approximation may degrade as additional arrivals become significant \cite{Urick1983}. Nevertheless, the LME can remain observable at short ranges \cite{ferguson2018sound}.

The coherent D-SR produces periodic interference fringes in frequency and time, whose structure varies systematically with the source-receiver geometry \cite{McCargar2013,qi2020passive}. Consequently, the LME has been exploited for passive localization, source-depth estimation, and signal separation. \cite{McCargar2013} exploited the depth-dependent spatial modulation of the LME using a deep vertical line array (VLA), introducing a physics-based Fourier-transform method to discriminate sources according to depth. \cite{liu2019source} demonstrated joint range-depth estimation of a broadband source from the frequency-depth acoustic-intensity distribution measured using a non-synchronous VLA. \cite{duan2014moving} used a single hydrophone to track D-SR multipath time delays and incorporated them into an extended Kalman filter (EKF) for joint estimation of source range, depth, and velocity. \cite{kapolka2008equivalence} showed that the two-path Lloyd's-mirror range relation and the waveguide-invariant relation become equivalent under conditions for which the waveguide invariant is approximately unity.

Spectral analysis is widely used for feature extraction in vessel classification, since machinery narrow-band and broad-band propulsion components provide discriminative spectral information. However, the simultaneous superposition of vessel spectra and their respective interference fringes can produce overlapping structures, making direct extraction increasingly ambiguous. Conventional methods extract periodicity via auto-correlation \cite{duan2014moving}. Cepstral analysis provides an alternative representation by transforming periodic spectral modulation into localized peaks in the quefrency domain. Originally introduced for the analysis of echoes and periodic spectral structure \cite{bogert1963quefrency}, the cepstrum has subsequently been employed for mechanical-fault detection in vibration analysis~\cite{randall2017history} and to multipath analysis in underwater acoustics~\cite{wu2001estimation,gao2008time,ferguson2019improved}. Extensions of conventional cepstral analysis have been proposed to enhance or suppress multipath-related components. \cite{ferguson2019improved} decomposed the power cepstrum into rahmonic and non-rahmonic components and estimated the latter for subtraction, thereby suppressing extraneous cepstral structure while retaining peaks associated with the multipath periodicity. \cite{czapiewska2020reduction} identified local cepstral maxima associated with delayed replicas and suppressed selected quefrency components to mitigate multipath distortion. \cite{das2013marine} exploited the homomorphic property of the cepstrum, and introduced cepstral liftering to reduce channel distortion prior to vessel classification. \cite{domingos2025mitigation} proposed adaptive temporal filtering of cepstral coefficients using a band-stop filter whose bandwidth is adjusted according to the relative intensity of the quefrency components.

Deep-learning methods provide a data-driven alternative to the explicit design of peak and line extractors by learning local and contextual structure directly from two-dimensional representations. In particular, semantic segmentation formulates dense prediction as the assignment of a class label to each pixel or sample, thereby partitioning an input representation according to the structures of interest \cite{long2015fully}. The U-Net architecture \cite{ronneberger2015u} implements this principle through an encoder path that progressively aggregates contextual information, an expanding decoder path that restores the output to the original spatial resolution, and skip connections that transfer higher-resolution features between them, mitigating information loss due to downsampling. An analogous trajectory-extraction problem arises in seismic first-arrival picking, where the objective is to recover a continuous arrival-time boundary from noisy measurements. \cite{hu2019first} formulated first-arrival picking as a binary U-Net segmentation problem.

Multi-source localization approaches often rely on receiver arrays,  whose spatial aperture provides additional information for separating simultaneous sources via beamforming, cross-correlation, etc., and converting the problem into single localization \cite{gong2015simultaneous, byun2019localization}. A single hydrophone provides a substantially simpler and lower-cost sensing configuration, but the measured pressure constitutes a mixture of the radiating sources, making source attribution under-determined without prior information \cite{roweis2000one}. Signal-separation techniques doesn't preserve the vessel-specific propagation structure \cite{lecoulant2025non}. 

By combining cepstral analysis, AIS-derived priors, and deep semantic segmentation, we formulate single-hydrophone multi-vessel TDOA extraction as a conditioned image-segmentation problem. The AIS information is transformed into a Gaussian delay prior representing the expected D-SR trajectory of the known vessel, enabling the network to recover the corresponding trajectory of the unknown vessel from the mixed cepstrogram. Evaluated under two-vessel Lloyd's-mirror propagation conditions, the proposed framework demonstrates that AIS conditioning can facilitate the extraction and attribution of continuous vessel-specific TDOA trajectories from a single acoustic measurement. 
This provides a practical route toward single-hydrophone multi-vessel delay estimation in partially observed maritime scenes.


\section{Problem Formulation}
\subsection{Lloyd's Mirror Interference}

    Similarly to \cite{das2013marine}, under the assumption of quasi-stationary channel, characterized mathematically as time-invariant channel in our processing time-window, we consider the linear convolutive underwater multipath mixing derived from 2 sources and received by a single hydrophone as the following mathematical model:
    
    \begin{equation}
    x[n]
    =
    x_{\mathrm{AIS}}[n] \ast h_{\mathrm{AIS}}[n]
    +
    x_{\mathrm{Target}}[n] \ast h_{\mathrm{Target}}[n]
    +
    w[n]
    \label{eq:received_signal_miso}
    \end{equation}

    \begin{equation}
    h_i[n]
    =
    \delta[n]
    +
    \alpha_i\delta[n-\tau_i],
    \label{eq:min_lloyd_channel}
    \end{equation}

    \begin{equation}
    H_i(f)
    =
    1+\alpha_i e^{-j2\pi f\tau_i}.
    \label{eq:min_lloyd_response}
    \end{equation}
    
    Each vessel \(i\in\{\mathrm{AIS},\mathrm{Target}\}\) emission represented by time-domain signal $x_i$, $h_i$ is channel impulse response (CIR) modeled as two echoes, \(\delta[n]\) is the discrete unit impulse, \(\tau_i\) is the TDOA, and \(\alpha_i\) is the signed reflected coefficient, \(w[n]\) is receiver-side ambient noise.
    
    \noindent
    \begin{minipage}{\columnwidth}
        \centering
        \includegraphics[
            width=\columnwidth,
            trim={0cm 0cm 5.3cm 0cm},
            clip
        ]{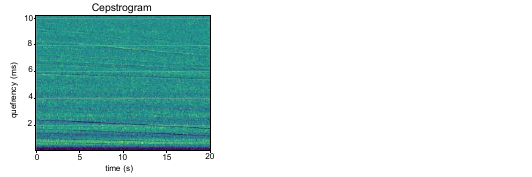}
        \captionof{figure}[Shallow summer-thermocline cepstrogram]{Shallow summer-thermocline cepstrogram, configuration with a receiver depth of $z_r=30m$ and two simultaneously emitting vessels. In addition to the desired direct-surface-reflected (D-SR) time-difference-of-arrival (TDOA) trajectories, several prominent cepstral peaks arise from other multipath-pair delays. In particular, the strong peak trajectory above $q=2ms$ is associated with the delay between the bottom-reflected (BR) and surface-bottom-reflected (SR-BR), as identified from the BELLHOP arrivals. These additional trajectories can be comparable to, or stronger than, the D-SR feature, illustrating the ambiguity of dominant cepstral peak selection in shallow-water multipath conditions.}
        \label{fig:summer_thermocline_multipath}
    \end{minipage}

    \begin{equation}
    P_x(f)
    \approx
    P_{\mathrm{AIS}}(f)|H_{\mathrm{AIS}}(f)|^2
    +
    P_{\mathrm{Target}}(f)|H_{\mathrm{Target}}(f)|^2
    +
    P_w(f)
    \label{eq:min_psd_sum}
    \end{equation}

    \begin{equation}
    |H_i(f)|^2
    =
    1+\alpha_i^2
    +
    2\alpha_i\cos(2\pi f\tau_i),
    \label{eq:min_lloyd_power}
    \end{equation}

     By applying DFT and power, \eqref{eq:min_psd_sum} is received. We assume vessel's emissions are mutually uncorrelated for the removal of cross-terms spectrogram computation by \cite{allen1977stft}.

    \begin{align}
    P_x(f)
    \approx&
    P_0(f)
    \Bigl[
    1
    +
    \eta_{\mathrm{AIS}}(f)
    \cos\left(2\pi f\tau_{\mathrm{AIS}}\right)
    \nonumber\\
    &\hspace{1.7cm}
    +
    \eta_{\mathrm{Target}}(f)
    \cos\left(2\pi f\tau_{\mathrm{Target}}\right)
    \Bigr]
    \label{eq:modulated_psd}
    \end{align}

    \begin{equation}
    P_0(f)
    =
    P_{\mathrm{AIS}}(f)(1+\alpha_{\mathrm{AIS}}^2)
    +
    P_{\mathrm{Target}}(f)(1+\alpha_{\mathrm{Target}}^2)
    +
    P_w(f)
    \label{eq:min_p0}
    \end{equation}

    \begin{equation}
    \eta_i(f)
    =
    \frac{2\alpha_iP_i(f)}{P_0(f)}
    \qquad
    i\in\{\mathrm{AIS},\mathrm{Target}\}
    \label{eq:min_eta}
    \end{equation}
    
    Taking the logarithm and using a finite truncated expansion of \(\log(1+u)\) \eqref{eq:cross_terms_log_series} 
    
    \begin{equation}
    \begin{aligned}
    \log P_x(f)
    &\approx
    \log P_0(f)
    +
    \sum_{r=1}^{M}
    \frac{(-1)^{r+1}}{r}
    \Xi^r(f), \\
    \Xi(f)
    &=
    \eta_{\mathrm{AIS}}(f)\cos(2\pi f\tau_{\mathrm{AIS}}) \\
    &\quad+
    \eta_{\mathrm{Target}}(f)\cos(2\pi f\tau_{\mathrm{Target}}).
    \end{aligned}
    \label{eq:cross_terms_log_series}
    \end{equation}

    The power cepstrum is then
    \begin{equation}
    c_x(q)
    =
    \mathcal{F}^{-1}_{f}
    \left\{
    \log P_x(f)
    \right\}.
    \label{eq:min_power_cepstrum}
    \end{equation}

\subsection{Problem Formulation}

        \begin{figure*}[tp]
            \centering
            \includegraphics[
                width=\textwidth,
                    ]{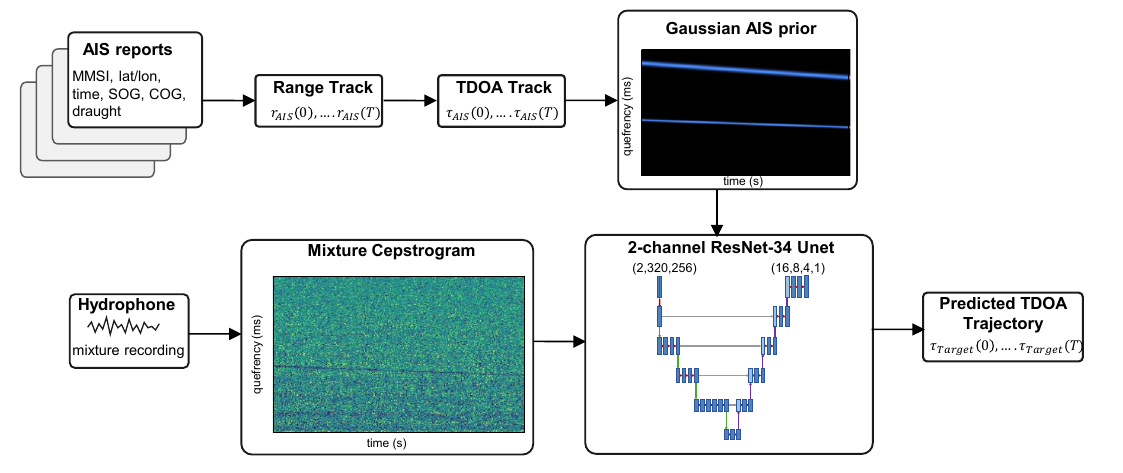}
            \caption{Proposed processing. Under the assumption of two dominant sources, comprising one automatic identification system (AIS) reporting vessel and non-reporting vessel in a Lloyd's-mirror-prominent environment, two input modalities are provided to the processing pipeline: a hydrophone acoustic recording and (AIS) reports. The acoustic recording contains the superimposed signatures of the simultaneously emitting vessels together with ambient noise and is processed to obtain a cepstrogram representation containing the corresponding time-difference-of-arrival (TDOA) features. The AIS reports are used to reconstruct the range track of the known vessel and to compute its direct-surface-reflected (D-SR) TDOA trajectory, represented as a Gaussian AIS prior using image theory. The mixture cepstrogram and AIS prior are then provided as the two input channels to a U-shaped convolutional neural network (U-Net), which predicts the TDOA trajectory of the non-reporting vessel.}
            \label{fig:model_methodology}
        \end{figure*}

        Several challenges arise from the considered objective and configuration, i.e., a single receiver, two simultaneously emitting sources, and the use of AIS data as auxiliary information. (a) The considered region is assumed to be dominated by the LME, however, additional propagation paths and corresponding TDOA pairs may also be present, e.g., those associated with direct and bottom-reflected arrivals, Fig.~\ref{fig:summer_thermocline_multipath} (b) The sources exhibit different source levels and generally occupy different ranges from the hydrophone, resulting in unequal received acoustic levels, where one source may dominate the mixture. (c) The AIS information is generated analytically and used as a prior input to the model, whereas the acoustic observations contain ambient noise and propagation variability, introducing a domain gap between the analytical and acoustic modalities.(d) The LME contributions appear additively in the power cepstrum, but also additional cross-terms that interfere with $r=1$ extraction Eq.~\eqref{eq:cross_terms_log_series}. These challenges are addressed in the following sections.

\section{Methodology:}
\subsection{Gaussian Heat-Map:}

    AIS measurements inherent uncertainties due to transducer error and reporting latency, resulting in distortion of the expected TDOA. Highest TDOA is received at closest-point-of-approach (CPA), i.e. minimum range from source to receiver. Errors in derived range have a substantial impact on accuracy. Rather than directly regressing a 1D TDOA, we represent delay as Gaussian heat map (GHM) in quefrency-time space, computed analytically from the image-theory \cite{jensen2011computational}.

    \begin{equation}
    \sigma_{\tau}{}(t) =
    \left|
    \frac{d\tau}{dr}
    \right|
    \sigma_r 
    \label{eq:heat_map_uncertaintiy}
    \end{equation}

    \begin{equation}
    GHM(q,t)= \exp\left[ -\frac{(q-n\tau_{AIS}(t))^2}{2\sigma_{\tau}^2(t)} \right]
    \label{eq:gaussian_heat_map_construction}
    \end{equation}

    $\sigma_r$, $\sigma_\tau$ range and TDOA uncertainty respectively $t$ time-frame, $q$ quefrency-bin corresponding to time-difference, $n$ rahmonic number.

\subsection{Model:}
    
    The proposed model follows a U-shaped Fully Convolutional Neural Network (U-net) \cite{ronneberger2015u} encoder-decoder architecture, where the cepstrogram mixture \(C_{\mathrm{mix}}\) and AIS-derived  \(GHM_{\mathrm{AIS}}\) are the two-channel input. 
    A ResNet-34 backbone initialized with ImageNet-pretrained weights is fine-tuned and used as the encoder to extract multiscale deep-context features, while a decoder restores the original time-quefrency resolution through up-sampling.

    \begin{equation}
    \begin{aligned}
    \mathcal{K}_t
    =
    \Bigg\{
    q_i \;\Bigg|\;
    &\sum_{j=1}^{Q}
    \mathbb{I}\!\left[
    \hat{GHM}(q_j,t)
    \right.\\[-0.2em]
    &\left.
    > \hat{GHM}(q_i,t)
    \right]
    < K
    \Bigg\}.
    \end{aligned}
    \label{eq:topk_candidates}
    \end{equation}
    
    Predicted heat-map, \(\hat{GHM}_{\mathrm{Target}}\), is normalized over the quefrency-axis with softmax, and by defined configuration undergoes an head operation, top-k Eq.~\ref{eq:topk_candidates} to get the smoothest trajectory or 1/2D CNN over the quefrency-axis. Training is supervised, soft-label KL-divergence between label to prediction is computed Eq.~\eqref{eq:soft_label_cross_entropy}. 

    \begin{equation}
    \mathcal{L}_{\mathrm{SKL}}
    =
    \frac{1}{T}
    \sum_{t=1}^{T}
    \sum_{q=1}^{Q}
    GHM(q,t)
    \log \frac{GHM(q,t)}{\hat{GHM}(q,t)}
    \label{eq:soft_label_cross_entropy}
    \end{equation}
    
    Together with the heat-map supervision, a differentiable delay-regression head is trained using a simple mean squared error (MSE) loss between the predicted delay trajectory $\hat{\tau}$ and the label $\tau$:
    \begin{equation}
    \mathcal{L}_{\tau}
    =
    \frac{1}{T}
    \sum_{t=1}^{T}
    \left(
    \hat{\tau}(t)-\tau(t)
    \right)^2 .
    \label{eq:tau_mse_loss}
    \end{equation}
    
    The final training objective 
    \begin{equation}
    \mathcal{L}
    =
    \mathcal{L}_{\mathrm{SKL}}
    +
    \lambda_{\tau}\mathcal{L}_{\tau},
    \label{eq:combined_heatmap_tau_loss}
    \end{equation}
    where \(\lambda_{\tau}\)controls the contribution of the scalar delay-regression term.
    
    \section{Simulation Framework}
    \label{sec:simulation_methodology}

\subsection{Motivation}
\begin{figure*}[tp]
        \centering
        \includegraphics[
            width=0.95\textwidth,
            keepaspectratio
        ]{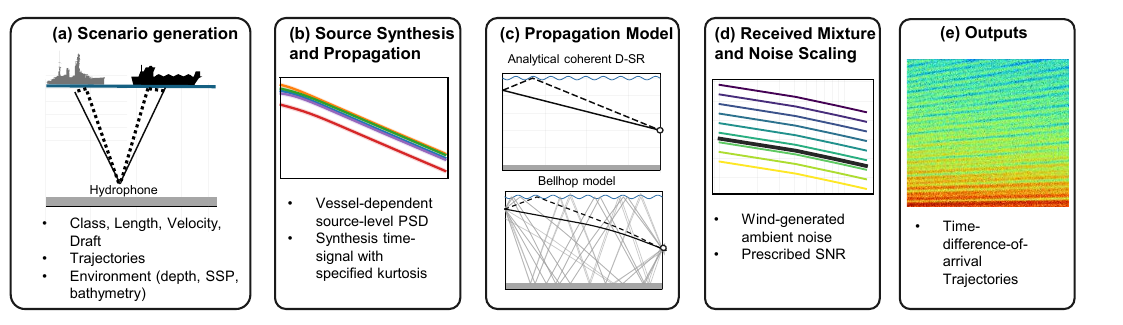}
        \caption{Synthetic two-vessel scenario simulation scheme. (a) Vessel class, length, draught, initial position, velocity, heading are randomly generated for each vessel, and trajectory created. (b) The source-level power spectral density model of \cite{macgillivray2021reference} is used to prescribe the broadband spectral shape of time-domain source signals generated with the specified kurtosis. (c) Each vessel waveform is propagated independently through the selected analytical Lloyd's-mirror or BELLHOP-based channel. (d) The resulting received vessel signals are then combined, and wind-generated ambient noise is added at the specified signal-to-noise ratio (SNR) to form the acoustic mixture. (e) The simulation outputs include the received mixture together with the corresponding propagation arrival labels used for training and evaluation.}
        \label{fig:simulation_pipeline}
    \end{figure*}

    Acoustic data collection is inherently complex, requiring specialized instrumentation, certified operators, accurate aggregation, fusion, and analysis of acoustic and AIS data. Consequently, only a limited number of underwater vessel-noise datasets have been published, most of which were developed primarily for single-source recognition or classification rather than multipath TDOA estimation \cite{irfan2021deepship,santosdominguez2016shipsear,elsborg2025acoustic}. Therefore, existing datasets do not satisfy the fundamental requirements for validating the proposed method. In particular, they generally lack synchronized AIS data, while hydrophone recordings contain propagation-induced multipath and channel coloration, making it difficult to isolate clean single or two-source signatures. A controlled simulation framework is introduced to generate the labeled train-test datasets, as illustrated in Fig.~\ref{fig:simulation_pipeline}.

\subsection{Source Simulation}

    The diversity of ship characteristics and operating conditions makes precise modeling of individual vessel acoustic signatures challenging, nevertheless, several measurement studies and empirical source models have been developed over the years. 
    \cite{arveson2000radiated} conducted detailed full-scale measurements of a modern cargo ship, identifying prominent tonal components associated with service generators, engine firing rate, and cavitation-induced blade-rate harmonics. 
    \cite{wales2002ensemble} evaluated the classical speed-length formulation using an ensemble of 54 merchant-ship source spectra in the $(30\text{--}1200~\mathrm{Hz})$ band and proposed an alternative rational-spectrum model for representing the broadband spectral envelope and its variability. \cite{wittekind2014simple} incorporated physical and operational characteristics, separating the radiated spectrum into low-frequency cavitation, machinery, and high-frequency cavitation components.
    
    Each target class (C) is randomly selected from the considered vessel classes, Table.~\ref{tab:table_vessel_classes} , and follows linear motion. It's initial position $(x_0,y_0)$, direction $\alpha\in[0,2\pi]$, speed (V), length (l), and draught (D) are randomly sampled, with speed, length, and draught perturbed by \(\pm10\%\) around the nominal values adopted for each class. The vessel source-level power spectral density (SL-PSD) follows the JOMOPANS-ECHO (J-E) model of \cite{macgillivray2021reference}, which was developed from source-level measurements in the ECHO dataset \cite{macgillivray2019slowing}. The J-E model provides a class, speed, length, and frequency-dependent monopole source spectral density level, expressed in \(\mathrm{dB~re}~1~\mu\mathrm{Pa}^2,\mathrm{m}^2/\mathrm{Hz}\). The published J-E spectra is normalized to a fixed equivalent source depth of \(6~\mathrm{m}\), whereas in order to introduce both level and geometrical variability, these levels are converted to a vessel-specific equivalent source depth of \(0.7D\), following the nominal source-depth convention as defined in ISO 17208-1. Further details of the model are provided in \cite{macgillivray2021reference}. The synthesized waveforms retain the broadband spectral envelope represented by the J-E model while excluding vessel-specific tonal structures that are of no interest for our study.
        
    For time-domain source simulation, the emitted signal can be represented as a realization of a stochastic process characterized by prescribed statistical properties, such as its mean, variance, and kurtosis. Ocean acoustic noise is generally colored rather than spectrally white ~\cite{wenz1962acoustic}. Although a Gaussian model may be justified when the received field results from the superposition of many weak and statistically independent contributions, this assumption may not hold when a small number of nearby sources dominate the acoustic field. The departure from Gaussianity can be characterized through the kurtosis $(\kappa)$, for which \(\kappa=3\) corresponds to a Gaussian distribution, while large kurtosis is commonly associated with strongly transient or impulsive signals \cite{muller2020application}. Providing the spectral shaping filter, derived from the PSD, \cite{webster1994random} provides a method for generation of samples with desired kurtosis. 
    

\begin{table}[t]
\caption{Vessel classes used in the study, with the reference speed $V_c$ and length $\bar l$ are taken from the source-level model of \cite{macgillivray2021reference}, and used to simulate the source-level power spectral density. A representative draught $D$ per class is additionally introduced to add time-difference-of-arrival geometry variability, and it's not part of \cite{macgillivray2021reference}. For each simulated target, the parameters are drawn independently within $\pm10\%$ of the class reference value. The source depth is set to $z_s = 0.7\,D$, and the acoustic source level is converted accordingly following ISO 17208-1.}

\label{tab:table_vessel_classes}
\begin{tabular}{lrrrcc}
\hline
Vessel class & $V_c$ (kn) & $\bar l$ (m) & $D$ (m)\\
\hline
Containership & 18.0 & 294 & 10.00 & \\
Cruise        & 17.1 & 268 &  8.00 & \\
Bulker        & 13.9 & 211 & 10.00 & \\
Tanker        & 12.4 & 186 &  9.50 & \\
Naval         & 11.1 &  79 &  6.25 & \\
\hline
\end{tabular}
\end{table}

\subsection{Channel}

    Channel response is designed with a simple LME \eqref{eq:min_lloyd_response} delay-and-sum model in the time domain, isovelocity $c$, and geometrical spreading as the propagation loss. By using a low-parameter analytical model we preserve the main geometrical cue, but ignore the channel's variability. Depth-variant SSP channel imposes refractions, distorting paths and time-arrivals in comparison to the image-theory, e.g. $GHM$ created analytically will not be aligned with $GHM$ from real recording, regardless of introduced uncertainty Eq.~\ref{eq:gaussian_heat_map_construction}.  BELLHOP is a Gaussian-beam ray-tracing model widely used for modeling high-frequency acoustic propagation in ocean waveguides, given configuration in discrete finite sets, provides eigenrays/arrivals and realistic CIR generation \cite{porter1987gaussian,siderius2008modeling}. Modeling an entire vessel transit requires simulation of a time-varying acoustic channel, i.e., the channel impulse response $h(t,\tau)$ should ideally be available at every sampling instant $t=nT$. However, performing a full BELLHOP simulation at every time instant is computationally expensive. Since BELLHOP provides CIRs only at discrete simulated locations (waymarks), directly applying these responses does not yield a continuous time-varying channel and may introduce discontinuities that can appear as artifacts in the resulting cepstrogram. Direct interpolation of the amplitudes and delays between simulated CIRs can also produce spurious intermediate delay peaks that do not correspond to physical propagation paths~\cite{liu2012doubly}. Path interpolation between adjacent simulations may similarly become unreliable because individual arrivals can appear or disappear as the source moves. \cite{siderius2008modeling} presents spatial simulation over a grid, performing delay corrections, local ray summation, and total weighting of the nearby grids to obtain a smoother time-varying response. However, the computational complexity increases with the number of grid points required to represent a larger propagation region. In this work, we adopt the waymark-based approach of~\cite{liu2012doubly}, which provides a systematic procedure for constructing a continuous time-varying channel through delay-aligned CIR interpolation between successive waymarks.
 
    Representative propagation environments were simulated: (a) The deep-water case used the canonical 5000-m Munk sound-speed profile \cite{Munk1974}. The seabed followed ~\cite{duan2012reliable}, with \(c_b=1650\) m/s, \(\rho_b=1.8\) g/cm\(^3\), and \(\alpha_b=0.5\) dB/\(\lambda\). Receiver depths of \(z_r=100,300,500\)m were examined. (b) The shallow-water case used a canonical Pekeris waveguide \cite{jensen2011computational}, with an isovelocity water column \(c_w=1500\) m/s over a sandy half-space with \(c_b=1800\) m/s, \(\rho_b=1.8\) g/cm\(^3\), and \(\alpha_b=0.5\) dB/\(\lambda\). This provides a simple non-refracting samples. (c) The stratified shallow-water case is a three-layer summer profile following the seasonal-thermocline structure described by \cite{Urick1983}, consisting of a surface mixed layer, a negative-gradient thermocline, and a near-isovelocity bottom layer. The same sandy seabed as in (b) was retained. This configuration introduces downward refraction and increased bottom interaction. 
    
    To quantify whether a configuration is adequately represented by D-SR pair, we define the following metrics:
    
    \begin{equation}
    \eta_{\mathrm{frames}}
    =
    \frac{N_{\mathrm{D-SR}}}{N_{\mathrm{frames}}},
    \label{eq:d_sr_appearance}
    \end{equation}
    
    \begin{equation}
    \eta_{\mathrm{D\text{-}SR}}
    =
    \frac{A_D^2+A_{SR}^2}
    {\sum_p A_p^2},
    \label{eq:d_sr_energy_contribution}
    \end{equation}
    \begin{equation}
    R_{D/SR}
    =
    \frac{A_D^2}{A_{SR}^2},
    \qquad
    \label{eq:d_sr_relative}
    \end{equation}

\begin{figure*}[tp]
        \centering
        \includegraphics[width= \textwidth]{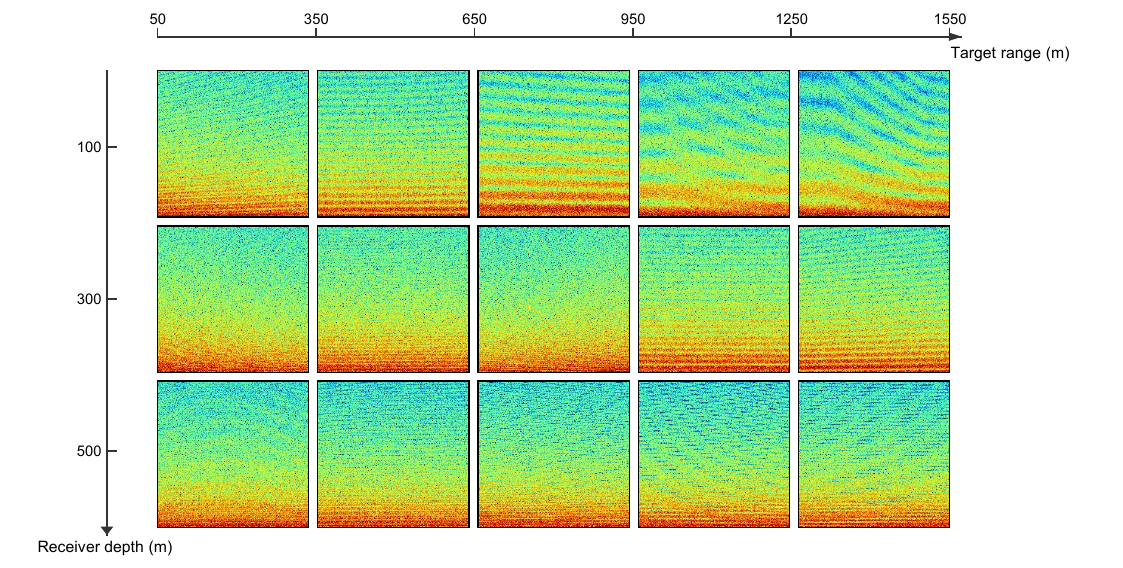}
        \caption{Spectrograms for the deep ocean configurations at receiver depths of 100, 300, 500m and target ranges from 50 to 1550m, at an SNR of \(+5\)~dB. The interference structure varies systematically with the source-receiver geometry. At shorter ranges, the larger direct surface-reflected (D-SR) time-difference-of-arrival (TDOA) produces more closely spaced spectral nulls, whereas the decreasing TDOA with increasing range results in wider null spacing. Increasing the receiver depth increases the D-SR path-length difference and hence the corresponding TDOA, leading to a denser interference pattern.}
        \label{fig:depth_range_deep}
    \end{figure*}

\begin{figure*}[tp]
        \centering
        \includegraphics[width=\textwidth]{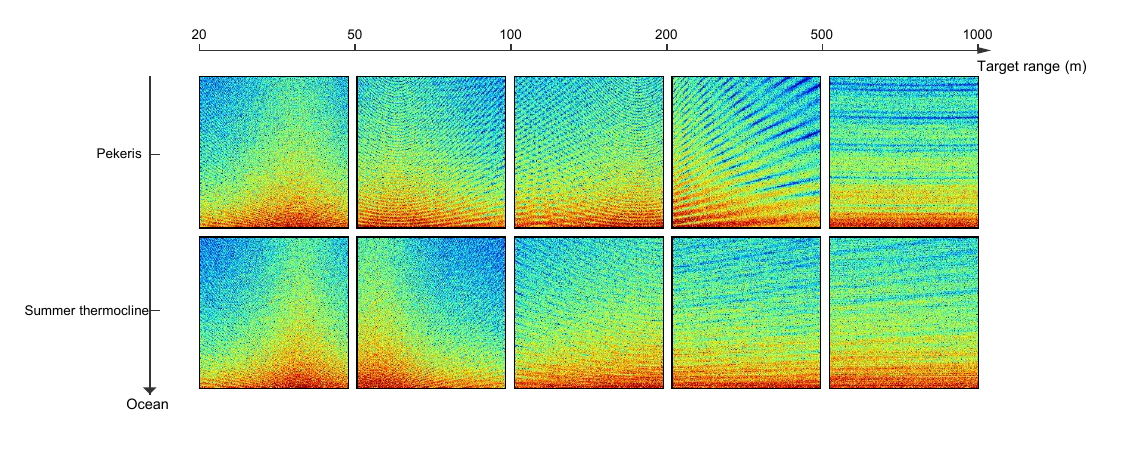}
        \caption{Spectrograms for the shallow-water Pekeris and summer-thermocline configurations at a receiver depth of 30~m and target ranges from 20 to 1000m, at an SNR of \(+5\)dB. As in the deep water configurations shown in Fig.~\ref{fig:depth_range_deep}, the interference spacing varies with target range as the relative delays between propagation paths change. At longer ranges, additional interference structures become apparent due to contributions from multiple propagation-path pairs, including the direct and bottom-reflected paths.}
        \label{fig:depth_range_shallow}
    \end{figure*}

    \begin{table}[t!]
\centering
\caption{Occurrence and dominance of the direct-surface-reflected (D-SR) time-difference-of-arrivals (TDOA) over the considered source-range intervals for each configuration, computed over the entire BELLHOP generated dataset.}
\label{tab:d_sr_metrics_table}

\scriptsize
\setlength{\tabcolsep}{3pt}
\renewcommand{\arraystretch}{1.08}

\begin{tabular}{@{}lccccc@{}}
\toprule
Environment
& $z_r$ (m)
& Range (km)
& \makecell{D--SR\\occurrence\\(Eq.~\ref{eq:d_sr_appearance})}
& \makecell{D--SR\\dominance\\(Eq.~\ref{eq:d_sr_energy_contribution})}
& \makecell{D\textbackslash SR \\fraction\\(Eq.~\ref{eq:d_sr_relative})} \\
\midrule

\multirow{3}{*}{Deep}
& 100 & 0--2.0 & $\approx 1$ & $\approx 1$ & 1.10--1.33 \\
& 300 & 0--2.0 & $\approx 1$ & $\approx 1$ & 1.03--1.05 \\
& 500 & 0--2.0 & $\approx 1$ & $\approx 1$ & 1.02--1.04 \\

\midrule

\multirow{4}{*}{Pekeris}
& \multirow{4}{*}{30}
& 0.03--0.10 & $\approx 1$ & 0.97 & 1.22 \\
&
& 0.10--0.30 & $\approx 1$ & 0.86 & 1.04 \\
&
& 0.30--0.50 & $\approx 1$ & 0.38 & $\approx 1$ \\
&
& 0.50--1.00 & $\approx 1$ & 0.29 & $\approx 1$ \\

\midrule

\multirow{4}{*}{\makecell[l]{Summer\\thermocline}}
& \multirow{4}{*}{30}
& 0.03--0.10 & $\approx 1$ & 0.84 & 1.20 \\
&
& 0.10--0.30 & $\approx 1$ & 0.39 & 0.88 \\
&
& 0.30--0.50 & $\approx 1$ & 0.09 & 0.51 \\
&
& 0.50--1.00 & $\approx 1$ & 0.04 & 0.42 \\

\bottomrule
\end{tabular}
\end{table}
    Eq.~\eqref{eq:d_sr_appearance} represents the fraction of frames in which both arrivals are present, where $N_{\mathrm{frames}}$ is the total number of frames and $N_{\mathrm{D-SR}}$ is the number of frames containing both arrivals. Eq.~\eqref{eq:d_sr_energy_contribution} represents the fractional contribution of the D--SR arrivals to the total received-path energy, where $A_p$ denotes the amplitude of each corresponding path. Eq.~\eqref{eq:d_sr_relative} quantifies the relative strength of the D and SR arrivals, with values close to unity indicating comparable path amplitudes, values greater than unity indicating a stronger direct arrival, and values below unity indicating a stronger surface-reflected arrival. The resulting D--SR metrics are summarized in Tab.~\ref{tab:d_sr_metrics_table}. The deep-water environment is well described by the two-path model, with all metrics remain approximately unity over the entire analysis range. In the Pekeris waveguide, D-SR dominance decreases from $0.97$ over $0.03$--$0.10~\mathrm{km}$ to $0.29$ over $0.50$--$1.00~\mathrm{km}$, indicating an increasing contribution from additional bottom-interacting arrivals, which become dominant at longer ranges. The summer thermocline environment exhibits an even stronger degradation, with D-SR dominance decreasing to approximately $0.04$ over the $0.50$--$1.00~\mathrm{km}$ interval. Despite this reduction in their combined contribution to the received field, the relative $R_{D/SR}$ strength remains of order unity over most intervals, indicating that the two selected arrivals can remain comparable in amplitude even when additional propagation paths dominate the total received energy. Example spectrograms for the deep- and shallow-water configurations are shown in Figs. \ref{fig:depth_range_deep} and \ref{fig:depth_range_shallow}.

\subsection{Ambient Noise}
    Ocean ambient noise arises from multiple sources \cite{wenz1962acoustic}, which can be broadly associated with different frequency ranges. At low frequencies, approximately below a few hundred hertz, ambient noise is strongly influenced by anthropogenic sources such as distant shipping and seismic exploration. At mid frequencies, extending from several hundred hertz to several tens of kilohertz, surface-related processes become increasingly important, including rainfall and particularly, wind-generated noise associated with breaking waves, bubble formation, and bubble oscillation. At still higher frequencies, approximately above \(20~\mathrm{kHz}\), thermal noise becomes increasingly significant \cite{hildebrand2009anthropogenic}. Sea-state conditions also affect acoustic propagation through the sea surface. Various empirical surface-reflection models account for effects such as surface roughness, and wind speed, which can reduce specular reflection and increase scattering \cite{audoly2017measurement}.
    
    The present analysis is restricted to the \(1\text{--}15~\mathrm{kHz}\) band, within which wind-generated surface noise represents an important ambient-noise contribution. Therefore, the empirical noise model described by \cite{hildebrand2021empirical} is adopted to define the ambient-noise spectral shape. 
    
    \begin{equation}
    \mathrm{SNR}
    =
    10\log_{10}
    \left(
    \frac{
    \sum_f P_{\mathrm{vessels}}(f)
    }{
    \sum_f P_{\mathrm{ambient}}(f)
    }
    \right) [dB]
    \label{eq:snr_psd_ratio}
    \end{equation}
    
    The generated noise is subsequently normalized and rescaled to obtain the desired signal-to-noise ratio (SNR) Eq.~\eqref{eq:snr_psd_ratio}, and a synthesis procedure similar to vessel-source simulation is employed.


\section{Experiments and Results}

\subsection{Benchmarks}

    The proposed method is compared against both non and learning-based alternatives. For non-learning, \(GHM_{\mathrm{AIS}}\) is computed with multiple rahmonics, and applied as smoother on the cepstrogram peaks, then head is applied on each time-frame to extract the desirable $\tau_{Target}$. For the learning-based comparison, several variants of the proposed ResNet-34 U-Net backbone are evaluated: (a) with and without AIS-derived input (b) propagation representation used for the AIS prior and the target, in particular, analytical \(GHM_{\mathrm{AIS}}\) is considered together with either analytical or bellhop \(GHM_{\mathrm{Target}}\) as the network output. The analytical representation is retained as the desired final output because it corresponds to the image-theory formulation. A summary of the results is provided in Table \ref{tab:summary_results}.

    \begin{algorithm}[!t]
\caption[Cross-term prominence estimation algorithm]{Cross-term prominence (CTP) estimation algorithm,  relative to the local cepstral background and the non-reporting-vessel fundamental TDOA.}
\label{alg:cross_term_algorithm}

\begin{algorithmic}[1]

\Require Mixture cepstrogram $C_{\mathrm{mix}}$,
TDOA trajectories $\tau_{\mathrm{AIS}}(t)$ and $\tau_{\mathrm{Target}}(t)$,
TPSW window $w$ and guard $g$, maximum order $r_{\max}$

\State
$\widetilde{C}_{\mathrm{mix}}
\gets
-C_{\mathrm{mix}}
-\min(-C_{\mathrm{mix}})$


\State
$\mathcal{X}
\gets
\left\{
\left|m\tau_{\mathrm{AIS}}
\pm n\tau_{\mathrm{Target}}\right|
\right.$

\Statex
\hspace{\algorithmicindent}
$\left.
:\;m,n\geq1,\;
m+n\leq r_{\max}
\right\}$

\State
$\mathrm{TPSW}_{\mathrm{Target}}
\gets
\operatorname{TPSW}
\left(
\widetilde{C}_{\mathrm{mix}},
\tau_{\mathrm{Target}},w,g
\right)$

\State
$P_{\mathrm{Target}}
\gets
\operatorname{mean}_{t}
\left[
\frac{
\widetilde{C}_{\mathrm{mix}}
\left(t,\tau_{\mathrm{Target}}(t)\right)
}{
\mathrm{TPSW}_{\mathrm{Target}}(t)
}
\right]$

\ForAll{$\tau_k\in\mathcal{X}$}

    \State
    $\mathrm{TPSW}_{k}
    \gets
    \operatorname{TPSW}
    \left(
    \widetilde{C}_{\mathrm{mix}},
    \tau_k,w,g
    \right)$

    \State
    $P_k
    \gets
    \operatorname{mean}_{t}
    \left[
    \frac{
    \widetilde{C}_{\mathrm{mix}}
    \left(t,\tau_k(t)\right)
    }{
    \mathrm{TPSW}_{k}(t)
    }
    \right]$

    \State
    $\mathrm{CTP}_k
    \gets
    \dfrac{P_k}{P_{\mathrm{Target}}}$

\EndFor

\State
$k^\star
\gets
\arg\max_k \mathrm{CTP}_k$

\State
\Return
$\mathrm{CTP}_{k^\star},
\;\tau_{k^\star}(t)$

\end{algorithmic}
\end{algorithm}

\subsection{Evaluation and Dataset Metrics}
\label{subsec:evaluation_metrics}

    Mean absolute error (MAE) between predicted and target TDOA. Additional normalized mean absolute error (NMAE) is used to enable comparison across configurations with different TDOA ranges. For each sample, the accumulated absolute error is normalized by the accumulated value of the corresponding ground-truth TDOA trajectory. The configuration-level NMAE is computed as a single ratio of sums over all valid frames and samples
        
    \begin{equation}
    \mathrm{MAE}_{n}
    =
    \frac{1}{T}
    \sum_{t=1}^{T}
    \left|
    \hat{\tau}(t)-\tau(t)
    \right|
    \label{eq:tau_mae}
    \end{equation}

    \begin{equation}
    \mathrm{NMAE}_{n}
    =
    100
    \frac{
    \displaystyle
    \sum_{t=1}^{T}
    \left|
    \hat{\tau}(t)-\tau(t)
    \right|
    }{
    \displaystyle
    \sum_{t=1}^{T}
    \tau(t)
    }
    \label{eq:tau_nmae}
    \end{equation}

    where $\tau(t)$ denotes the ground-truth D-SR TDOA, $\hat{\tau}(t)$ denotes its estimate. To quantify the acoustic dominance between Target and AIS vessels, the received target to interference ratio (TIR) is defined \eqref{eq:tir_received}
    \begin{equation}
    \mathrm{TIR}
    =
    10\log_{10}
    \left(
    \frac{P_{\mathrm{Target}}}
    {P_{\mathrm{AIS}}}
    \right)
    \quad [\mathrm{dB}],
    \label{eq:tir_received}
    \end{equation}
    where \(P_{\mathrm{Target}}\) and \(P_{\mathrm{AIS}}\) are the powers of the source's time signals.

\subsection{Mixture complexity and diagnostic metric}

    Cross-terms Eq.\eqref{eq:cross_terms_log_series} may negatively affect the proposed model by producing cepstral peaks that resemble a fundamental TDOA trajectory, i.e. $\tau_{\mathrm{AIS}}$ and $\tau_{\mathrm{Target}}$. To quantify the prominence of these cross-terms, a cross-term prominence (CTP) metric is computed for each sample as specified by Algorithm.\ref{alg:cross_term_algorithm}, where two pass split window (TPSW) is used for background estimation and normalization, ~\cite{struzinski1984performance}. Pearson~\cite{pearson1896vii} and Spearman~\cite{spearman1961proof} correlation coefficients are used to assess the relationship between the sample-level mean CTP and the corresponding TDOA estimation error. Across the deep-water and near-range shallow-water configurations, the correlation between CTP and NMAE remains negligible, as shown in Fig.~\ref{fig:cross_term_deep}.

    \begin{minipage}{\columnwidth}
    \centering
        \includegraphics[
            trim={0 0.2cm 2cm 0}, clip,
            width=\columnwidth,
            keepaspectratio
        ]{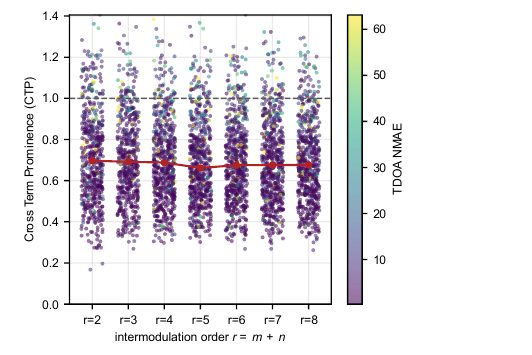}
        \captionof{figure}{Cross-term prominence (CTP) as a function of intermodulation order $r=m+n$. Each point represents one evaluated cross-term and is colored by the corresponding time-difference-of-arrival (TDOA) normalized mean absolute error (NMAE) obtained with model$_3$, across all the deep configuration. The dashed horizontal line at $\mathrm{CTP}=1$ denotes equal prominence of the cross-term and the non-reporting-vessel fundamental TDOA, values above unity indicate a cross-term that is more prominent than the fundamental and may therefore increase ambiguity in TDOA extraction and mapping. Red markers and the connecting line indicate the mean CTP at each intermodulation order. Most cross-terms satisfy $\mathrm{CTP}<1$, while the mean CTP varies only weakly with intermodulation order.}
        \label{fig:cross_term_deep}
    \end{minipage}

\subsection{Results:}

    Following the simulation methodology described in Section~\ref{sec:simulation_methodology}, we simulate analytical and bellhop samples, 1000-200-200, 500-200-200 train-val-test respectively, each over a duration of 20 seconds. Target's trajectory is sampled at the AIS rate $1\mathrm{Hz}$. Single ambient model Beaufort 4 \cite{hildebrand2021empirical} is used and rescaled, ratio drawn from $\mathrm{SNR}\sim\mathcal{U}(-20,20)\,\mathrm{dB}$. The mixture is sampled at $f_s=30\,\mathrm{kHz}$ and band-limited to $1-15\mathrm{kHz}$. It is converted to a cepstrogram via a short-time Fourier transform with a $1024$-point window, followed by the log-magnitude inverse transform, and a lifter restricting the quefrency to our analysis window of $\tau\in[0.2,10.2]\,\mathrm{ms}$. Each cepstrogram is resized to a fixed grid of $Q\times T = 320\times256$, which forms the network input together with the AIS prior of the known vessel.

    \begin{table*}[!t]
\centering
\caption[TDOA error of all models across propagation configurations]{TDOA error of all models across propagation configurations for $SNR = 20dB$. Each entry reports
$\mathrm{NMAE}_{\tau}$ (\%) / $\mathrm{MAE}_{\tau}$ (ms).
Model$_1$ is trained on the merged analytical deep-water datasets at
$z_r=100$ and $300~\mathrm{m}$ over the considered SNR grid, whereas
model$_2$ is trained on the corresponding merged BELLHOP datasets.
Model$_3$ is trained at a single SNR on pooled analytical and BELLHOP data
from deep at $z_r=100$ and $300~\mathrm{m}$, and Pekeris $z_r = 30$ at and close-range of $< 300m$. Model$_4$ uses the same pooled-data training strategy but is restricted to the two near-range shallow-water configurations, Pekeris and summer thermocline at $z_r = 30$, and close-range of $< 300$
Bold entries indicate the lowest error for each propagation configuration
within the corresponding evaluation setting.}
\label{tab:summary_results}

\scriptsize
\setlength{\tabcolsep}{3.0pt}
\renewcommand{\arraystretch}{1.10}

\begin{tabular}{@{}llcccccc@{}}
\toprule
Setting
& Model
& AIS prior
& \makecell{Deep\\$z_r=100$ m}
& \makecell{Deep\\$z_r=300$ m}
& \makecell{Deep\\$z_r=500$ m}
& \makecell{Pekeris\\near}
& \makecell{Summer thermocline\\near} \\
\midrule

\multirow{8}{*}{\makecell[l]{A: Analytical image /\\analytical label}}

& \multirow{2}{*}{model$_1$}
& AIS
& \textbf{6.0 / 0.057}
& \textbf{2.2 / 0.056}
& \textbf{2.5 / 0.091}
& 14.7 / 0.251
& 18.7 / 0.339 \\
&
& no AIS
& 33.3 / 0.312
& 27.0 / 0.676
& 23.4 / 0.865
& 33.1 / 0.564
& 35.4 / 0.640 \\

\addlinespace
& \multirow{2}{*}{model$_2$}
& AIS
& 34.3 / 0.321
& 16.1 / 0.403
& 10.3 / 0.382
& 35.7 / 0.608
& 37.3 / 0.675 \\
&
& no AIS
& 46.6 / 0.437
& 31.7 / 0.796
& 25.2 / 0.932
& 39.8 / 0.678
& 39.6 / 0.717 \\

\addlinespace
& \multirow{2}{*}{model$_3$}
& AIS
& 27.0 / 0.253
& 15.7 / 0.393
& 12.3 / 0.453
& \textbf{3.7 / 0.062}
& \textbf{5.8 / 0.106} \\
&
& no AIS
& 48.1 / 0.452
& 29.1 / 0.730
& 25.3 / 0.937
& 29.4 / 0.502
& 26.9 / 0.487 \\

\cmidrule(lr){2-8}

& Cepstrum + GHM mask
& AIS
& 92.9 / 0.872
& 69.0 / 1.729
& 67.6 / 2.500
& 73.8 / 1.258
& 73.6 / 1.333 \\

& Cepstrum + GHM mask + top-$k$
& AIS
& 93.4 / 0.876
& 61.0 / 1.529
& 60.9 / 2.253
& 67.8 / 1.156
& 67.4 / 1.220 \\

\midrule

\multirow{6}{*}{\makecell[l]{B: BELLHOP image /\\BELLHOP label}}

& \multirow{2}{*}{model$_1$}
& AIS
& 27.4 / 0.223
& 18.6 / 0.400
& 14.8 / 0.493
& 14.3 / 0.235
& \textbf{40.4 / 0.576} \\
&
& no AIS
& 46.0 / 0.374
& 36.0 / 0.775
& 21.1 / 0.902
& 33.8 / 0.553
& 51.4 / 0.733 \\

\addlinespace
& \multirow{2}{*}{model$_2$}
& AIS
& 10.6 / 0.086
& 7.4 / 0.160
& 5.7 / 0.191
& 29.0 / 0.475
& 101.5 / 1.446 \\
&
& no AIS
& 46.7 / 0.379
& 35.3 / 0.761
& 27.7 / 0.923
& 35.8 / 0.586
& 70.2 / 1.001 \\

\addlinespace
& \multirow{2}{*}{model$_3$}
& AIS
& \textbf{5.8 / 0.047}
& \textbf{6.3 / 0.135}
& \textbf{4.8 / 0.159}
& \textbf{5.0 / 0.082}
& 53.2 / 0.759 \\
&
& no AIS
& 45.2 / 0.367
& 35.2 / 0.758
& 33.7 / 1.120
& 34.4 / 0.564
& 61.2 / 0.872 \\

\midrule

\multirow{8}{*}{\makecell[l]{C: BELLHOP image /\\analytical label}}

& \multirow{2}{*}{model$_1$}
& AIS
& 34.3 / 0.278
& 26.1 / 0.563
& 20.6 / 0.686
& 14.3 / 0.235
& 41.7 / 0.595 \\
&
& no AIS
& 52.8 / 0.428
& 44.9 / 0.967
& 32.0 / 1.064
& 33.8 / 0.553
& 50.0 / 0.713 \\

\addlinespace
& \multirow{2}{*}{model$_2$}
& AIS
& 14.9 / 0.121
& 9.9 / 0.213
& 10.0 / 0.334
& 35.2 / 0.576
& 104.5 / 1.490 \\
&
& no AIS
& 42.3 / 0.343
& 35.8 / 0.771
& 25.4 / 0.847
& 41.0 / 0.672
& 66.5 / 0.947 \\

\addlinespace
& \multirow{2}{*}{model$_3$}
& AIS
& \textbf{10.7 / 0.087}
& \textbf{8.6 / 0.186}
& \textbf{8.1 / 0.269}
& \textbf{5.7 / 0.093}
& 45.7 / 0.652 \\
&
& no AIS
& 41.6 / 0.338
& 36.8 / 0.793
& 27.5 / 0.915
& 29.8 / 0.488
& 73.5 / 1.047 \\

\addlinespace
& \multirow{2}{*}{model$_4$}
& AIS
& 42.6 / 0.346
& 39.3 / 0.845
& 42.5 / 1.413
& 6.0 / 0.098
& \textbf{11.9 / 0.170} \\
&
& no AIS
& 50.3 / 0.408
& 55.2 / 1.188
& 67.6 / 2.251
& 33.9 / 0.554
& 44.8 / 0.639 \\

\bottomrule
\end{tabular}
\end{table*}

    Table.~\ref{tab:summary_results} presents the TDOA extraction performance of the learned models and the cepstral baseline, for $SNR=20dB$. Each entry reports $\mathrm{NMAE}_{\tau}$ (\%) / $\mathrm{MAE}_{\tau}$ (ms). Model$_1$ is trained on the merged analytical deep-water datasets at $z_r=100$ and $300~\mathrm{m}$, whereas model$_2$ is trained on the corresponding merged BELLHOP datasets. Model$_3$ is trained at a single $SNR = 20 dB$ on pooled analytical and BELLHOP data from deep water $z_r=100$ and $300~\mathrm{m}$ and Pekeris $30m$ at near range, $<300m$. Model$_4$ uses the same pooled-data training strategy but is restricted to the two near-range shallow-water configurations, Pekeris and summer thermocline. The table is divided to 3 sections, based on the input-output setting of the model. In Setting~B, the network primarily learns to extract the target trajectory from the multipath-contaminated cepstrogram, $C_{\mathrm{mix}}$, using a BELLHOP-derived trajectory as supervision. Setting~C is the principal evaluation for the proposed objective, the input cepstrogram is generated using BELLHOP propagation, while the desired output remains the analytical D-SR delay trajectory used by the AIS-assisted formulation, i.e. it introduces an additional requirement: the extracted propagation-dependent structure must also be mapped onto the corresponding analytical D-SR representation. Consequently, the task combines trajectory extraction from $C_{\mathrm{mix}}$ with propagation-domain mapping.

\begin{figure*}[tp]
        \centering
        \includegraphics[width=\textwidth]{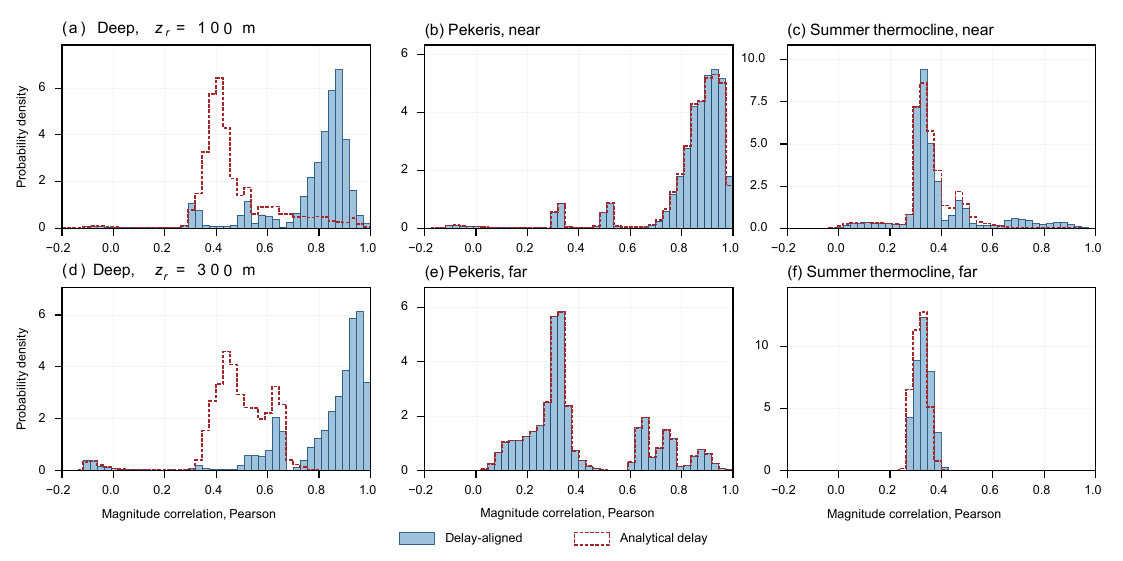}
        \caption{Per-waymark Pearson magnitude-correlation distributions between the BELLHOP channel impulse response (CIR) and the analytical response for the considered propagation configurations. The delay-aligned case places the analytical direct-surface-reflected (D-SR) pair at the time-difference-of-arrival (TDOA) obtained from BELLHOP and therefore primarily reflects two-path shape similarity. The analytical-delay case uses the D-SR predicted by image theory. Differences between the two distributions indicate the additional mismatch introduced by the analytical delay prediction.}
        \label{fig:an_vs_bh_fitting}
    \end{figure*}

\begin{figure*}[tp]
        \centering
        \includegraphics[width=\textwidth]{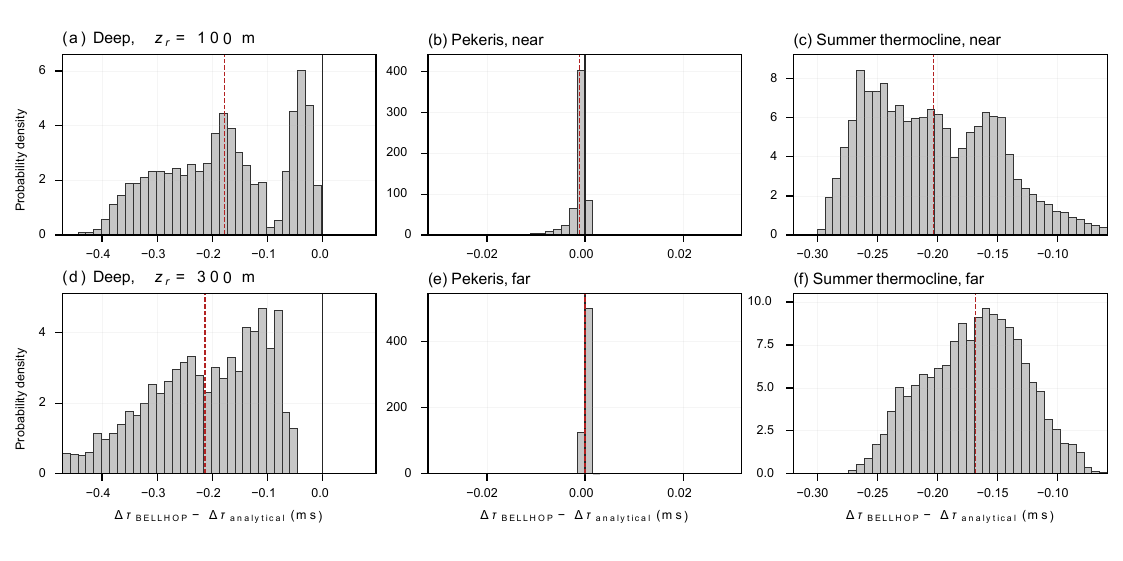}
        \caption{Distribution of the direct-surface-reflected (D-SR) time difference of arrival (TDOA) mismatch between BELLHOP and the analytical image-theory model for the considered propagation configurations, defined as $\Delta\tau_{\mathrm{BH}}-\Delta\tau_{\mathrm{an}}$. The dashed vertical line denotes the mean signed delay offset. (b,e) The Pekeris cases remain centered close to zero, whereas the (a,d) refracting deep-ocean and (c,f) summer-thermocline environments exhibit systematic negative delay offsets.}
        \label{fig:an_vs_bh_distribution}
    \end{figure*}

    Across settings, the learned models substantially outperform the non-learning cepstral baseline, but also reveals a strong dependence on the propagation configurations represented during training. Suppressing the AIS-prior channel at inference produces a substantial degradation across nearly all configurations. For example, in Setting~C the NMAE of model$_3$ increases from $10.7\%$ to $41.6\%$ at $z_r=100$~m and from $5.7\%$ to $29.8\%$ for Pekeris, while model$_4$ increases from $11.9\%$ to $44.8\%$ for the summer-thermocline case. These results confirm that the learned estimators make substantial use of the AIS-derived prior. In deep water, model$_1$ is the most accurate model in setting A and least in setting B, deep-ocean configurations, whereas model$_2$ the opposite, indicating the importance of training on the representative channel. Additional insights of CIR between bellhop to analytical are in Figs.~\ref{fig:an_vs_bh_fitting}--\ref{fig:an_vs_bh_distribution}. indicating strong Lloyd's mirror effect in both cases, but different TDOA distribution.

    Across all settings model$_3$ achieves the lowest error on the Pekeris near dataset. Specifically, in setting C, model$_3$ attains NMAE values of $8.1$--$10.7\%$ for the deep-water configurations and $5.7\%$ for Pekeris, but degrades to $45.7\%$ for the unseen summer-thermocline scene. Model$_4$ exhibits the complementary behavior. Having been trained only on the near-range Pekeris and summer-thermocline configurations, it achieves $6.0\%$ and $11.9\%$, respectively, while its errors increase to $39.3$--$42.6\%$ for the deep-water configurations. The pronounced cross-configuration differences therefore indicate specialization to the propagation environments and TDOA ranges represented during training, with limited out-of-distribution generalization when these conditions change substantially. Transfer across receiver depth within the same deep-water environment is comparatively strong. Model$_3$ achieves an NMAE of only $4.8\%$ at the unseen $z_r=500$~m configuration, compared with $5.8\%$ and $6.3\%$ at the two training depths. The same behavior remains evident in Setting C. Thus, increasing receiver depth within the same propagation environment does not itself cause the large degradation observed elsewhere.
    
    The shallow-water results should be interpreted in the context of the sampled geometry. Both the Pekeris and summer-thermocline datasets are restricted to the near-range region, where the D-SR interference contribution is comparatively strong and its delay signature is more pronounced. The low errors obtained by model$_4$ therefore demonstrate good performance within this near-range shallow-water regime, rather than generalization over the complete shallow-water range. Moreover, the Pekeris and summer-thermocline cases differ in both SSP and water depth, so their contrast reflects a change in the overall multipath structure rather than the effect of the SSP alone.

    For all configurations, e.g. deep-ocean case at $z_r=300m$, the three models exhibit a similar dependence on test SNR, as shown in Fig.~\ref{fig:snr_deep_300}. The TDOA NMAE decreases consistently as SNR increases up to $\approx0 dB$ where it doesn't continue to significantly improve, with the largest errors occurring under the lowest-SNR conditions and substantially lower errors at moderate and high SNR.
    
\begin{figure*}[tp]
        \centering
        \includegraphics[width=\textwidth]{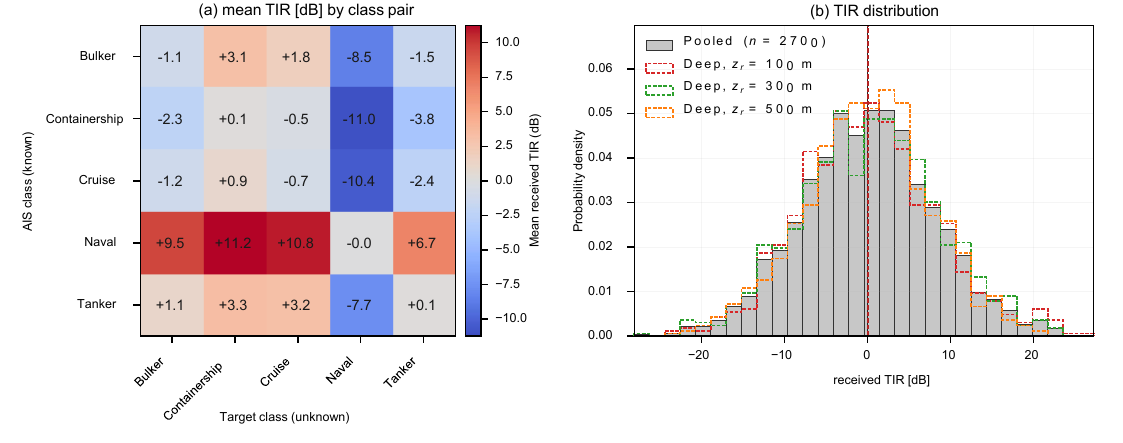}
        \caption{Target to interference ratio (TIR) ratio in $dB$ (a) between the reporting to the non-reporting vessel (b) and overall density across the deep-ocean pooled datasets. At (a), the Naval vessel is substantially weaker than all other classes, whereas container is the strongest, but by a small margin. At (b), TIR distribution is generally normal, and doesn't alter significantly by configuration.}
        \label{fig:tir_deep_distribution}
    \end{figure*}

    Figure~\ref{fig:tir_deep_distribution} shows that the received target to interference ratio (TIR) depends on the vessel-class pairing, while the overall TIR distribution remains broadly similar across the considered deep-ocean receiver depths. The naval vessel produces substantially lower TIR when it is the non-reporting vessel, whereas the containership generally gives the highest TIR, although only by a small margin relative to the other classes. The pooled TIR distribution is approximately normal and varies only modestly with receiver-depth configuration.
    
\begin{figure*}[tp]
        \centering
        \includegraphics[trim={0 0 1cm 0}, clip, width=\textwidth]{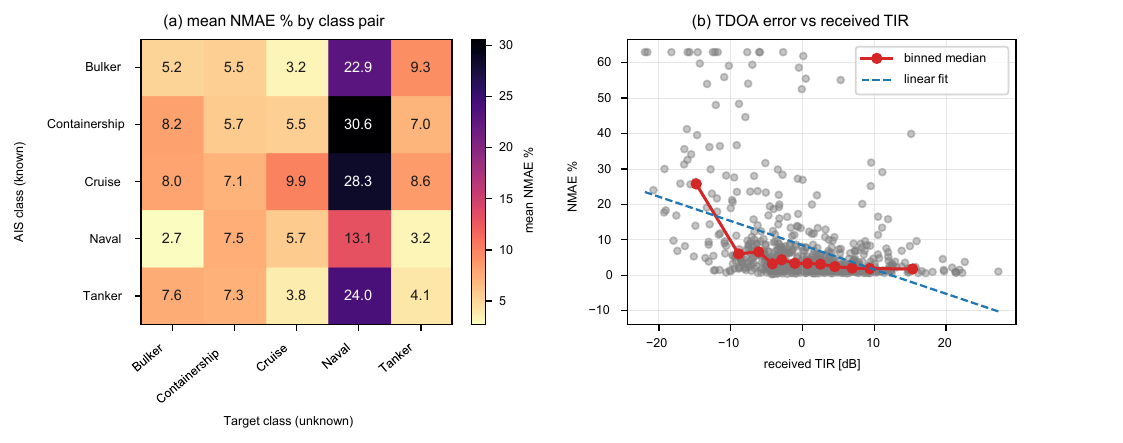}
        \caption{Relation between Target to interference ratio (TIR) ratio to model$_3$ error. (a) normalized mean absolute error by pair vessel's class, indicating correlation with respect to Fig.~\ref{fig:tir_deep_distribution}, specifically high error for the naval vessel class, when it's the non-reporting vessel. (b) NMAE as a function of TIR plot, indicating most of samples below the negative linear fit, but yet computation of \cite{pearson1896vii,spearman1961proof} achieve similar $~-0.4$, indicates correlation between higher TIR values to lower model's results.}
        \label{fig:tir_error_bellhop_deep}
    \end{figure*}

    The relationship between TIR and the model$_3$ error is shown in Fig.~\ref{fig:tir_error_bellhop_deep}. The class-pair results are consistent with the TIR analysis, with the naval non-reporting vessel cases exhibiting the largest NMAE. At the sample level, NMAE generally decreases as the received TIR increases, as indicated by the negative linear trend and the similar Pearson and Spearman correlation coefficients of approximately $-0.4$. This indicates a moderate association between higher TIR values and lower TDOA estimation error.

    \noindent
    \begin{minipage}{\columnwidth}  
        \centering
        \includegraphics[
            trim={0cm 0.4cm 0cm 0cm}, clip,
            width=\columnwidth,
            keepaspectratio
        ]{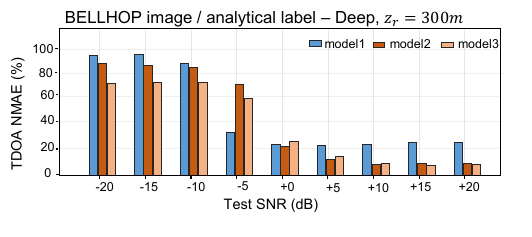}
        \captionof{figure}{Time difference of arrival (TDOA) normalized mean absolute error (NMAE) as a function of test signal-to-noise ratio (SNR) for the deep-ocean BELLHOP case at $z_r = 300m$, evaluated using BELLHOP inputs and analytical outputs. The three models exhibit similar SNR-dependent behavior, with the error decreasing as SNR increases.}
        \label{fig:snr_deep_300}
    \end{minipage}

    \noindent

    \clearpage
    \makeatletter
    \global\@colroom\@colht
    \global\vsize\@colroom
    \makeatother

\section{Conclusion}
    This paper proposed a learning based solution of extracting an important parameter, time difference of arrival (TDOA), of a non-reporting vessel, in rather standard configuration, which can be used for downstream task such as range estimation or complete tracking. By incorporating BELLHOP simulations, we quantitatively defined the requirements and demonstrated the existence of the Lloyd's mirror effect in simulation. Overall, the results distinguish between transfer within a propagation family, e.g., deep environment at different receiver depths, and transfer across propagation domains, e.g., from deep to shallow environments. Receiver-depth extrapolation within the deep-ocean environment is handled effectively, whereas changes in SSP, waveguide structure, and the associated TDOA distribution lead to much larger errors when those conditions are absent from training. The requirement to extract the target TDOA trajectory from a realistic multipath observation and map it to the analytical direct-surface-reflected (D-SR) trajectory, is largely satisfied, and the use of AIS-derived information indicates a practical route toward single-hydrophone multi-vessel TDOA estimation. Our framework can be generalized and adapted to motion and range-depth estimation using existing state predictor filters, extended to more than two vessels, and made robust to different environments and configurations by introducing corresponding training data, e.g., for non-flat bathymetry.

\section*{Declaration of Generative AI and AI-assisted technologies in the writing process}
    During the preparation of this work the authors used ChatGPT in order to improve readability and language. After using this tool/service, the authors reviewed and edited the content as needed and take full responsibility for the content of the publication.


\printcredits

\bibliographystyle{cas-model2-names}

\bibliography{references}



\end{document}